\documentclass[11pt]{article}

\usepackage[margin=1in]{geometry}
\usepackage{times}
\usepackage[numbers,square,comma]{natbib}
\usepackage{enumitem}
\usepackage{tikz}
\usetikzlibrary{arrows.meta, positioning}
\usepackage{booktabs}
\usepackage{array}
\usepackage{graphicx}
\usepackage{amsmath}
\usepackage{fancyvrb}
\usepackage{fvextra}
\title{SOLM: Self-Organizing Lattice Memory for LLM Agents}

\author{Asrith Dasari \\ ServiceNow}

\date{}

\begin{document}

\maketitle

\begin{abstract}
Long-term memory for LLM agents requires imposing structure on an
ever-growing history, but several recent memory architectures pay for
that structure with real, per-message LLM calls: A-Mem generates a
structured note and re-evaluates evolution for a set of neighboring
memories on every insertion, MemTree re-aggregates content across an
average of over three ancestor nodes per insertion, and Zep extracts
entities, relations, and deduplicates edges via multiple LLM calls per
episode. This construction cost scales with memory volume, tying a
deployment's throughput directly to model inference capacity.

SOLM's structure-building (bottom-up placement,
quantization-error-driven splitting, cross-branch \emph{weak links})
needs zero LLM calls, computed from embeddings alone. Its only
LLM usage: one fixed call per query for generation, and one
cheap small-model call per message for importance scoring;
this is the sole cost scaling with volume, far lighter than A-Mem,
MemTree, or Zep's per-insertion costs. Weak links
directly address what we call \emph{aggregation dilution}: a cluster's
centroid can fail to resemble a query even when a member buried inside
it would match well, causing that whole branch to be wrongly discarded.
(A non-generative reranking step narrows and reorders
an already-retrieved pool at query time and is not counted here; see
Section~\ref{sec:cost}.)

On LongMemEval-S, a controlled ablation (mean over 3 independent runs)
shows weak links yield a relative accuracy improvement of 7.7\%
(68.6\% to 74.0\%) at matched settings; at nearly identical
retrieved-context size, SOLM outperforms
a flat similarity-retrieval baseline by a relative 13.8\% (mean over 3
runs: 76.0\% vs.\ 66.7\%); and
accuracy scales predictably with the retrieved-context budget: 76.0\%,
83.0\%, and 86.0\% when the top-5, top-10, and top-15 retrieved
memories, respectively, are used as answer context. These results show
that competitive
long-term memory accuracy does not require scaling LLM usage in
proportion to memory volume.
\end{abstract}

\section{Introduction}
\label{sec:intro}

LLM agents deployed in long-running, multi-session settings cannot rely
on the context window alone to remember what has happened, and
re-processing the full history at every turn does not scale as
conversation history grows. A common alternative is to impose explicit
structure on the accumulated history (clustering, summarization, or
graph construction) so that only a small, relevant slice needs to be
retrieved at query time.

Existing memory systems typically pay for this structure with real LLM
calls made during construction, and this cost is often unbounded:
A-Mem generates a structured note and re-evaluates a set of existing
neighboring memories on every insertion; MemTree re-aggregates
content across an average of more than three ancestor nodes per
insertion; and Zep extracts entities and relations and deduplicates
edges via several LLM calls per ingested episode. Because this cost
scales with memory volume, a deployment's throughput becomes tied
directly to model inference capacity as users, messages, and
concurrent sessions grow.

Separately, hierarchical, centroid-based memory structures introduce a
structural risk we call \emph{aggregation dilution}: a cluster's
centroid is a lossy aggregate of its members, and top-down retrieval that
compares a query only against centroids can prune an entire branch even
when a specific member buried inside it would have matched well. This
is not a bug particular to any one system: it is an inherent cost of
aggregating many things into one vector, one a purely hierarchical
design has no mechanism to recover from once a branch is pruned.
Appendix~\ref{sec:dilution-proof} derives this precisely.

We take the position that a production memory system should neither
rely extensively on LLM calls for memory management, nor give up
recoverability once a branch has been pruned by centroid similarity
alone. SOLM addresses aggregation dilution from both directions, via
embedding-only computation: a cluster whose members have grown
disproportionately heterogeneous proactively splits into two more
internally coherent siblings (Section~\ref{sec:splitting}), keeping
each centroid a faithful aggregate of a narrower group and reducing
how often a poorly representative centroid arises in the first
place; and \emph{weak links} (cross-branch, same-layer associative
connections) give a pruned branch a second, associative path back
into contention when a mismatch still occurs despite that.

This paper contributes:

    \begin{itemize}[leftmargin=*, itemindent=0pt]
        \item A self-organizing hierarchical memory lattice combining
        bottom-up placement, quantization-error-driven growth and
        splitting, and asymmetric depth-scaled top-down beam search,
        with minimal LLM usage: one fixed call per query plus a
        per-message small-model call, far cheaper than prior
        systems' per-insertion calls.
        \item A characterization of aggregation dilution as a
        structural risk in centroid-based hierarchical retrieval, and
        weak links as a zero-LLM-call mitigation.
        \item A controlled ablation on LongMemEval-S, run 3 times
        independently per condition: isolating weak links' effect
        (7.7\% relative mean accuracy improvement, non-overlapping
        ranges), a matched-context comparison against flat similarity
        retrieval (13.8\% relative improvement, likewise
        non-overlapping), and how accuracy scales with
        retrieved-context budget.
        \item As a secondary, less controlled comparison (six of
        seven published systems share a GPT-4o-mini backbone; SOLM
        uses Gemini Flash 3.5, without thinking or reasoning) against
        seven published memory systems on the same split, plus a
        per-category analysis: SOLM's accuracy matches the strongest
        of them despite far fewer LLM calls during memory
        construction, with single-session-preference recall its main
        weakness.
        \item A preliminary accuracy result on the full 500-question
        LongMemEval-M set, to our knowledge the first reported
        among the systems compared here
        (Section~\ref{sec:longmemeval-m}).
    \end{itemize}

\section{Related Work}
\label{sec:related}

Recent agentic memory systems consistently pay their LLM cost at
construction time, and that cost is often neither fixed nor bounded.
A-Mem generates a full structured note (context, keywords, tags) for
every memory and separately re-evaluates a pool of nearest-neighbor
memories for possible evolution on every insertion, incurring multiple
additional LLM calls beyond the note-generation step itself, scaling
with the configured neighbor-pool size \cite{amem}. MemTree updates
its memory structure along the root-to-leaf traversal path identified
for each new piece of information, requiring repeated LLM calls to
re-aggregate content at each ancestor node visited, a cost that scales
with tree depth \cite{memtree}. Zep
builds a temporal knowledge graph via several distinct LLM-based steps
per ingested episode (entity extraction with a reflection step, entity
resolution, fact extraction, and fact/edge deduplication), though the
exact number of calls per episode is not reported \cite{zep}. MemOS
treats memory as a managed system resource with scheduling, layering,
and lifecycle governance for its MemCube abstraction, but likewise does
not quantify the LLM-call cost of constructing or consolidating a
MemCube \cite{memos}. None of these four systems reports its construction-time LLM-call cost
as a fixed, bounded quantity independent of memory volume.

LongMemEval \cite{longmemeval} is the benchmark against which we
evaluate SOLM throughout this paper: it tests five core long-term
memory abilities (information extraction, multi-session reasoning,
temporal reasoning, knowledge updates, and abstention) and defines two
standard settings, LongMemEval-S (roughly 115K tokens per haystack) and
LongMemEval-M (roughly 500 sessions and 1.5M tokens per haystack); we
evaluate on the former. Of the four systems above, Zep and MemOS both
evaluate on LongMemEval specifically; we report their published numbers,
alongside several further systems reported in MemOS's own comparison
table, in Table~\ref{tab:longmemeval} (Section~\ref{sec:results}).

\section{Method}
\label{sec:method}

SOLM represents every unit of memory, a raw ingested message and every
cluster above it, as a single node type spanning layers $0$ through
$n$. A layer-0 node holds one raw memory: its text content and
embedding centroid are fixed forever at creation, and it is never
merged, split, or otherwise touched again. A layer-$\geq 1$ node is a
cluster: its centroid is the weighted mean of its children's
centroids, and its child list points at layer-0 memories, other
clusters, or a mix of both. The depth cap $n$ is a configuration
parameter fixed in advance by the operator, not learned or adjusted by
the algorithm itself; in practice, every branch grows to reach exactly
this ceiling regardless of how few memories it ends up containing.
Section~\ref{sec:hyperparam-selection} discusses a simple heuristic
motivating our choice of $n$.

\subsection{Importance Scoring and the Layer-$n$ Reference}
\label{sec:importance}

At insertion, a single small-language-model call scores the new
memory's importance on a fixed integer scale from its content alone.
If that score meets or exceeds a configured threshold, a second,
independent node is created directly at the top layer $n$, with the
new memory as its only child and its centroid copied exactly from that
memory's own embedding rather than produced by any averaging process.
This reference node competes normally in later insertions and in
retrieval, like any other top-level node: importance alone does not
force a memory into retrieved context, since relevance to the query
still governs what is ultimately retrieved. The memory's own parent
pointer is left pointing at its natural cluster parent, unchanged, so a
sufficiently important memory becomes reachable via two independent
paths, its ordinary cluster placement and this direct, layer-skipping
shortcut. This is the only point in the pipeline besides final answer
generation where a model call occurs.

\subsection{Bottom-Up Placement and Centroid Propagation}

A new memory is always created as a fresh layer-0 node. Placement then
proceeds recursively one layer up, starting from layer 1: at each
layer, the new node's centroid is compared by cosine similarity
against existing clusters at that layer, and it joins the most similar
one if that similarity clears a join threshold, or becomes a brand-new standalone
cluster node otherwise.

\begin{figure}[t]
\centering
\begin{tikzpicture}[scale=1.0, every node/.append style={scale=0.75},
    node/.style={circle, draw, minimum size=0.5cm, inner sep=0pt, font=\scriptsize},
    strong/.style={-{Latex[length=2mm]}, thick},
    weak/.style={dashed, gray, thick},
    ref/.style={dotted, thick},
    label/.style={font=\small\itshape},
]

\foreach \i/\x in {1/0,2/1,3/2,5/4,6/5,7/6,8/7}
    \node[node, fill=blue!10] (m\i) at (\x,0) {};
\node[node, fill=red!20, draw=red!60!black, very thick] (m4) at (3,0) {};
\node[label, anchor=east] at (-0.9,0) {layer 0};

\node[node, fill=green!10] (c1) at (0.5,1.6)  {};
\node[node, fill=green!10] (c2) at (2.5,1.6)  {};
\node[node, fill=green!10] (c3) at (4.5,1.6)  {};
\node[node, fill=green!10] (c4) at (6.5,1.6)  {};
\node[label, anchor=east] at (-0.9,1.6) {layer 1};

\node[node, fill=green!10] (d1) at (1.5,3.2) {};
\node[node, fill=green!10] (d2) at (5.5,3.2) {};
\node[label, anchor=east] at (-0.9,3.2) {layer 2};

\node[node, fill=green!10] (e1) at (1.5,4.8) {};
\node[node, fill=red!20, draw=red!60!black, very thick]    (r1) at (3.5,4.8) {};
\node[node, fill=green!10] (e2) at (5.5,4.8) {};
\node[label, anchor=east] at (-0.9,4.8) {layer $n$};

\draw[strong] (c1) -- (m1);
\draw[strong] (c1) -- (m2);

\draw[strong] (c2) -- (m3);
\draw[strong] (c2) -- (m4);

\draw[strong] (c3) -- (m5);
\draw[strong] (c3) -- (m6);
\draw[strong] (c3) -- (m7);

\draw[strong] (c4) -- (m8);

\draw[strong] (d1) -- (c1);
\draw[strong] (d1) -- (c2);
\draw[strong] (d2) -- (c3);
\draw[strong] (d2) -- (c4);
\draw[strong] (e1) -- (d1);
\draw[strong] (e2) -- (d2);

\draw[weak] (c2) -- (c3);
\draw[weak] (e2) -- (r1);

\draw[ref, red!60!black] (r1) -- (m4);

\draw[strong, blue!60!black] (8,0) -- (8,4.8)
    node[midway, left, label, sloped, fill=white, inner sep=4pt] {bottom-up insertion};

\draw[strong, blue!60!black] (-2.4,4.8) -- (-2.4,0)
   node[midway, left, label, sloped, fill=white, inner sep=4pt] {top-down retrieval};

\end{tikzpicture}
\caption{\footnotesize SOLM lattice structure. Solid arrows are strong parent-child
links (vertical, built bottom-up); dashed gray edges are weak links
(horizontal, cross-branch, same layer); the dotted red edge is a
layer-$n$ reference, created only when a memory's importance score
clears the threshold, skipping directly from the top layer to that
layer-0 memory. Every edge shown is constructed by vector arithmetic
alone, except the layer-$n$ reference edge, which depends on the
importance-scoring model call (Section~\ref{sec:importance}).}
\label{fig:architecture}
\end{figure}
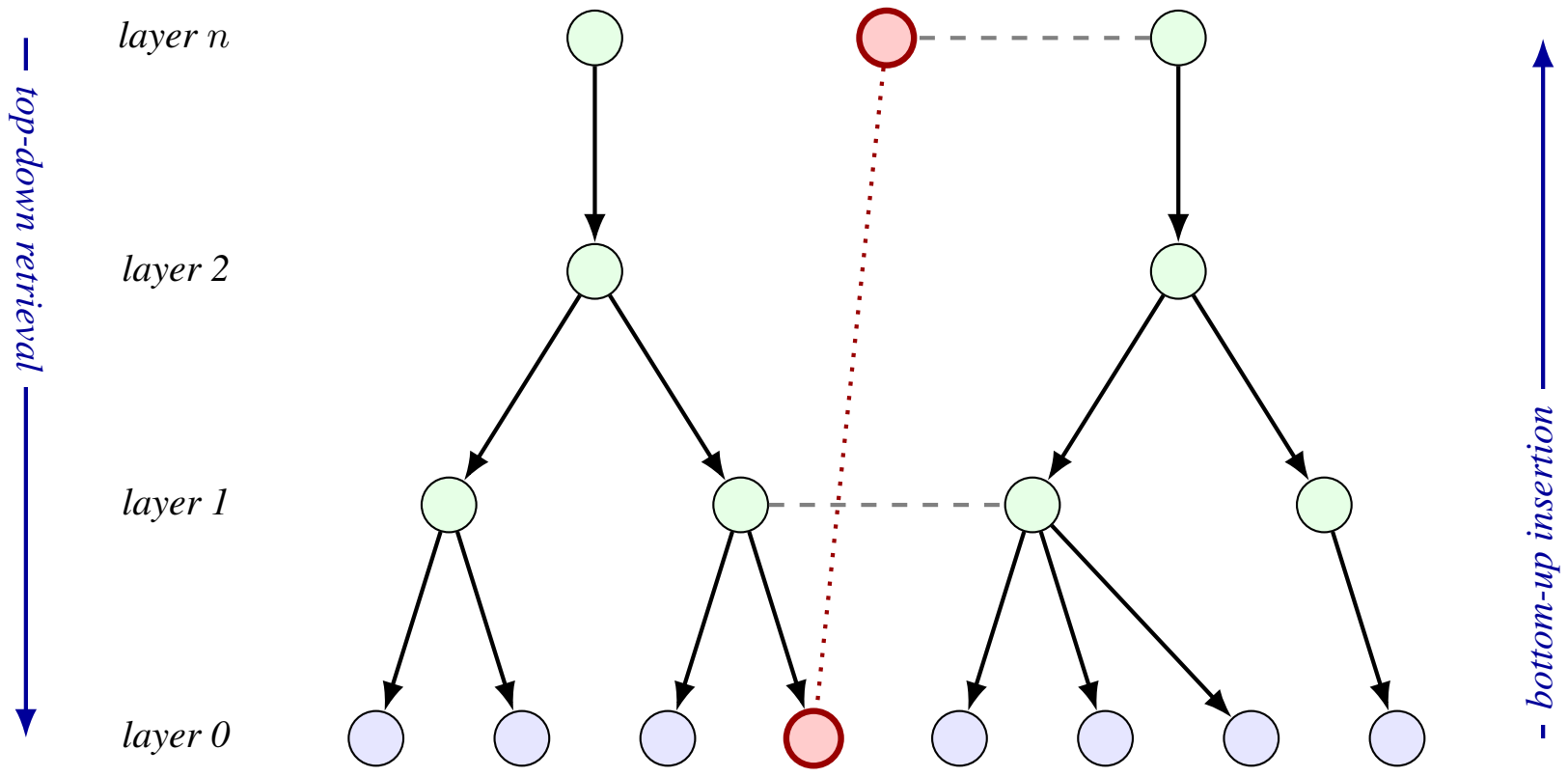

If it joins an existing cluster, that cluster's centroid is recomputed
as a count-weighted average incorporating the new member: $c
\leftarrow \frac{n_c \cdot c + v_{\text{new}}}{n_c + 1}$, where $n_c$
is the cluster's member count before the update. Because the parent's
own centroid has now shifted, the same join-or-create decision repeats
one layer further up using this updated centroid. This propagation
continues layer by layer until it either creates a new top-level
cluster or reaches layer $n$ itself, so a single insertion can touch
every layer of its branch in one pass. This entire cascade is pure
vector arithmetic and involves no LLM call at any point. Figure~\ref{fig:architecture}
illustrates the resulting lattice, including the weak links and
layer-$n$ reference introduced in the following subsections.

\subsection{Cluster Splitting}
\label{sec:splitting}

Each cluster maintains a decayed quantization-error accumulator $qe$,
updated on every new member as $qe \leftarrow \lambda \cdot qe +
(v_{\text{new}} - c_{\text{old}})^2$, where $c_{\text{old}}$ is the
cluster's centroid before the new member is folded in and $\lambda$ is
a decay rate. A cluster is only checked for splitting once it has
accumulated at least a minimum number of members $\mu$; below that
size, a small sample's $qe$ is not yet a meaningful signal of
heterogeneity, and the check is skipped regardless of the cluster's
current $qe$. Once a cluster has reached $\mu$ members, it splits once
$qe_{\text{node}} > \tau \cdot qe_{\text{parent}}$, i.e., once it has
become disproportionately more heterogeneous than its own parent. A
split
partitions the cluster's members into two count-weighted-coherent
groups via a distance-seeded 2-means procedure; the original node keeps
one group and its identity, and a new sibling node, at the same layer
under the same parent, takes the other. Top-level clusters, having no
parent centroid to compare against, are never split.

\subsection{Weak Links}

Weak links are formed in an explicit batch pass rather than inline
during insertion, since forming links against a still-changing lattice
couples linking decisions to structure that has not yet stabilized. In
a
continuously-running production deployment, this same batch pass would
be invoked on a periodic or as-needed basis, for example as a
maintenance-window job triggered against whatever has accumulated so
far. In our evaluation setting, by contrast, each haystack is a bounded
batch of messages known in advance, so we invoke this pass exactly
once, after every message in that haystack has been ingested, rather
than on a recurring schedule. Within this pass,
nodes at each layer are processed in descending order of their own
$qe$: this prioritizes the clusters most likely to be hiding a buried
member that centroid-based descent would prune past, letting the nodes
with the most to gain from a weak link claim their candidates first,
before the scarce per-layer slots run out.

For each node, candidates are drawn from the same-layer nearest
neighbors of its centroid, filtered to cross-branch pairs (confirmed by
walking parent pointers to the root) exceeding a threshold
$\tau_{\text{weak}}$, intentionally looser than the join threshold
since a weak link is an associative hint rather than a placement
decision. Among qualifying candidates, order is refined via Reciprocal
Rank Fusion (RRF) \citep{cormack2009reciprocal} across two axes: similarity rank and a heterogeneity
rank given by the candidate's own $qe$, descending. For a candidate $c$,
\[
\text{RRF}(c) = \frac{1}{k_{\text{rrf}} + \text{rank}_{\text{sim}}(c)}
+ \frac{1}{k_{\text{rrf}} + \text{rank}_{qe}(c)},
\]
where $\text{rank}_{\text{sim}}(c)$ is $c$'s rank among the qualifying
candidates by cosine similarity to the node's centroid (rank 1 being
most similar), $\text{rank}_{qe}(c)$ is $c$'s rank by its own $qe$
(rank 1 being highest), and $k_{\text{rrf}}$ is a damping constant.
Candidates are then ordered by descending $\text{RRF}(c)$.
$\tau_{\text{weak}}$ remains a hard gate throughout this process, and
fusion only reorders already-qualifying candidates. Each node's link count is capped at $p_{\text{weak}}$ per
layer. Weak-link formation costs zero LLM calls: every signal used,
embeddings and the $qe$ accumulator, is
already available without a model call. Weak links are a mandatory
part of the architecture we propose for deployment;
Section~\ref{sec:results} disables
them only for a controlled ablation measuring their contribution, not
to suggest they are optional in practice.

\subsection{Retrieval and Answer Generation}
\label{sec:cost}

Retrieval descends the lattice top-down, re-shortlisting at each
level by cosine similarity to the query. A beam-width parameter $k$
sets the shortlist size at the top layer; the shortlist widens
quadratically toward layer 0, with width $(n - \ell + 1)^2 \cdot k$ at
layer $\ell$ ($k$ at the top layer, $\ell = n$; largest just above
the raw memories, $\ell = 1$), since pruning mistakes near the top,
where a whole branch can be discarded on one centroid comparison, are
costlier than mistakes near the bottom, where each node covers far
fewer memories. At each layer, surviving nodes pull in weak-linked
neighbors via bounded breadth-first traversal, controlled by a hop
limit $h$ ($h = 1$ adds only directly weak-linked neighbors; larger
$h$ chains further before children are collected), bounded because
weak links are an escape hatch, not a graph to explore exhaustively.

Child expansion checks each child's actual layer rather than
assuming it sits exactly one layer below its parent: a layer-$n$
reference node's (Section~\ref{sec:importance}) single child is a
layer-0 memory several layers down, and checking its real layer lets
that memory be collected immediately, skipping every intermediate
layer, via the same expansion step used for ordinary descent.

Layer-0 memories collected across the descent are ranked by cosine
similarity to the query, and only the top $r \cdot m$ of them
(rerank-pool multiplier $r$) are passed to a cross-encoder reranker
\citep{nogueira2019passage}, with the rest discarded. The reranker
scores the query and each candidate jointly, and this score replaces
cosine order for selecting
the final top-$m$ within that small, fixed-size pool, bounding cost
regardless of how many memories survived the descent. A candidate too
long for the reranker's token budget is split into chunks overlapping
by $o$ tokens, each scored independently, with the highest-scoring
chunk standing in for the whole candidate so nothing is silently
truncated; the overlap keeps a boundary-straddling sentence from
being cut from every chunk. This reranker is a small, non-generative
scoring model, not an autoregressive LLM call, so its cost (a
deterministic forward pass per candidate, sub-second on CPU for the
pool sizes used here) is not counted toward the two-call model
described below. Like weak links, reranking is a mandatory
part of the architecture we propose for deployment.

The top-$m$ memories selected this way, each paired with its
original timestamp, are assembled into a single prompt alongside the
query and handed to one LLM call to produce the final answer. Across
the whole pipeline, at most two points make a model call: the
small-model importance-scoring call described above, and this one
call per query to generate the final answer. Every other operation
described in this section is deterministic vector arithmetic, with a
cost that depends only on embedding dimensionality and the number of
nodes touched, not on model inference capacity. This is normally a
two-call model; the LongMemEval-M run
(Section~\ref{sec:longmemeval-m}) is the one exception, where the
importance-scoring call is skipped for the infrastructural reason
given there, making it a one-call model (generation only). The
scoring call is also the only one of the two whose per-run cost
scales with haystack size, since it runs once per ingested message
rather than once per query.

\section{Experimental Setup}
\label{sec:setup}

\subsection{Dataset, Pipeline, and Models}
\label{sec:models}

We evaluate on LongMemEval-S \citep{longmemeval}
(Section~\ref{sec:related}): 500 questions spanning six types, 30
of which are abstention variants requiring the system to recognize
insufficient information; we report the 470 regular and 30
abstention questions' accuracy separately. Each question has its
own independent haystack, so we build a fresh SOLM instance per
question: every message is ingested, weak links are built once
ingestion completes (Section~\ref{sec:method}), the question is
retrieved against, an answer generated, and judged against ground
truth via LongMemEval's official judge prompt (a separate branch
handles the 30 abstention questions).

Five models fill five non-overlapping roles: Qwen2.5-7B (local, via
Ollama) scores each ingested message's importance
(Section~\ref{sec:importance}); Gemini Flash 3.5 (without thinking /
reasoning), run at temperature 0, generates the answer; a
BAAI/bge-reranker-base cross-encoder performs reranking
(Section~\ref{sec:method}); a Claude Sonnet 4.5 model, likewise run
at temperature 0 via an internal inference gateway, judges
generated answers against ground truth using LongMemEval's official
prompt verbatim; and a sentence-transformer model embeds messages
and queries for both SOLM and the vanilla-RAG baseline.

Although the generation and judge models are both run at temperature
0, hosted LLM APIs do not guarantee bitwise-deterministic output at
this setting, due to non-deterministic GPU kernel execution order
and provider-side batching; this is the source of
the run-to-run variance reported in
Sections~\ref{sec:ablation}~and~\ref{sec:flat-retrieval}, not any
non-determinism in lattice construction or retrieval, which is
deterministic vector arithmetic (Section~\ref{sec:method}).

\subsection{Baseline}

We compare against a vanilla-RAG baseline sharing every SOLM
component except the memory structure itself: the same embedding
model embeds every haystack message once, the top-$m$ by flat
cosine similarity to the query are retrieved (no lattice, clusters,
weak links, importance scoring, or reranking), and the same
generation model produces the answer. Holding embeddings and
generation fixed isolates the retrieval mechanism, hierarchical
lattice versus flat similarity search, as the only variable tested.

\subsection{Hyperparameter Selection}
\label{sec:hyperparam-selection}

Hyperparameter values in Table~\ref{tab:config} were primarily set
through domain intuition and informal estimation prior to systematic
evaluation, rather than through iterative tuning or grid search
against this benchmark. Within that informal process, some values
were intelligent guesses backed by some domain reasoning, while
others were closer to arbitrary choices with no particular
justification beyond needing some value to run experiments with. We
did not conduct a systematic search process against the evaluation
set, though we cannot rule out minor adjustments to individual
values during early development. We report this plainly rather than
implying a fully controlled selection process; these values should
be treated as unvalidated defaults, and a practitioner deploying
SOLM on a different workload should expect to retune them against
representative data.

Every Table~\ref{tab:config} value besides the depth cap $n$ (set
via this section's heuristic per dataset scale) was fixed using only
LongMemEval-S and applied unchanged to LongMemEval-M
(Section~\ref{sec:longmemeval-m}); importance scoring itself is
additionally disabled for that run for the infrastructural reason
given there. Accuracy holding up despite the $\sim$10x larger
haystack and this second change is a preliminary check against
overfitting to S, not formal validation.

One exception to this manual selection process is the depth cap $n$:
for a balanced hierarchical structure with branching factor $b$, the
expected number of layers needed to hold $N$ items follows $n \approx
\lceil \log_b(N) \rceil$. Using $\mu = 10$ (Table~\ref{tab:config}) as
a proxy for a typical branching factor and $N \approx 500$ messages
per LongMemEval-S haystack, this gives $\lceil \log_{10}(500) \rceil =
3$ layers, corresponding to a top-layer index of $n=2$ under our
0-indexed convention (Section~\ref{sec:method}), matching our
configured value. We offer this as a rough consistency check rather
than a rigorous derivation, since it assumes a perfectly balanced
lattice that our join-threshold and splitting dynamics do not
guarantee in practice.

Hyperparameter-selection methodology is also inconsistently reported
among the systems in Table~\ref{tab:longmemeval}: Zep \citep{zep},
MIRIX \citep{mirix}, Mem0 \citep{mem0}, and MemTree \citep{memtree}
state only final values with no selection process disclosed; A-Mem
\citep{amem} instead reports a sensitivity sweep against the same
benchmark used for its final results, not a held-out split, and uses
that sweep to select its deployed value. Our reported values,
including $\theta_{\text{imp}}=8$, were all set the same informal way
described above, consistent with the former pattern rather than
A-Mem's. We flag this as a limitation shared with, not unique to,
our work.

\section{Results}
\label{sec:results}

\subsection{Effect of Weak Links}
\label{sec:ablation}

Table~\ref{tab:ablation} isolates the effect of weak links with every
other setting held fixed ($k=5$, $m=5$), reporting the Overall column
as the mean (and range) across 3 independent runs to characterize
run-to-run variance. Removing
weak links from retrieval costs a mean 5.3 accuracy points on regular
questions (68.6\% vs.\ 74.0\%), a relative improvement of 7.7\% when
weak links are present; critically, the two configurations' ranges
across all 3 runs (68.3--68.9\% off vs.\ 73.8--74.3\% on) never
overlap, so this gap is not an artifact of a single lucky run.(variance arises from generation/judge non-determinism at temperature 0; see Section~\ref{sec:models})
As a complementary paired test, taking a majority vote across the 3
runs per question (denoising each condition to one correctness label
per question) and running McNemar's test on the resulting
agreement/disagreement pattern rejects the null of no difference
($\chi^2=8.80$, $p=0.0030$, $n=470$).
Appendix~\ref{sec:retrieval-recall} breaks this down further at the
retrieval level with session-level Recall@$k$.

\begin{table}[h]
\centering
\tiny
\resizebox{\linewidth}{!}{%
\begin{tabular}{lrrrrrrrr}
\toprule
Configuration & SS-User & SS-Asst & SS-Pref & Multi-S & Know-Upd & Temp-Reas & Overall & Abst. \\
\midrule
Weak links off & 88.5\% & 94.6\% & 52.2\% & 49.0\% & 89.4\% & 58.0\% & 68.6\% (68.3--68.9) & 83.3\% \\
Weak links on  & 92.2\% & 97.6\% & 51.1\% & 57.0\% & 93.1\% & 65.1\% & \textbf{74.0\% (73.8--74.3)} & 83.3\% \\
\bottomrule
\end{tabular}%
}
\caption{Effect of weak links on LongMemEval-S at $k=5$, $m=5$, every
other setting held fixed. Every column reports the mean across 3
independent runs; Overall additionally shows the range. Abst.\ =
abstention accuracy; other column abbreviations as in
Table~\ref{tab:longmemeval}.}
\label{tab:ablation}
\end{table}

\subsection{Effect of Retrieved-Context Budget}

Table~\ref{tab:context-budget} varies $m$ at $k=20$ with weak links on,
alongside the average number of context tokens each configuration
actually assembles for answer generation (measured directly from the
retrieved memories returned per question, not estimated). Accuracy
increases monotonically with $m$, but with diminishing returns: moving
from $m=5$ to $m=10$ costs roughly 1,570 additional tokens per query
for a 7-point gain, while moving from $m=10$ to $m=15$ costs a
similar additional token budget (roughly 1,650 tokens) for only a
3-point gain.

\begin{table}[h]
\centering
\tiny
\resizebox{\linewidth}{!}{%
\begin{tabular}{rrrrrrrrrr}
\toprule
$m$ & Ctx(tok) & SS-User & SS-Asst & SS-Pref & Multi-S & Know-Upd & Temp-Reas & Overall & Abst. \\
\midrule
5  & 1{,}381 & 94.3\% & 94.6\% & 46.7\% & 63.2\% & 89.7\% & 69.9\% & 76.0\% & 83.3\% \\
10 & 2{,}948 & 91.4\% & 96.4\% & 46.7\% & 77.4\% & 92.3\% & 77.4\% & \textbf{83.0\%} & 66.7\% \\
15 & 4{,}594 & 95.7\% & 98.2\% & 53.3\% & 82.0\% & 92.3\% & 82.0\% & 86.0\% & 80.0\% \\
\bottomrule
\end{tabular}%
}
\caption{Accuracy versus retrieved-context budget on LongMemEval-S,
$k=20$, weak links on. The $m=5$ row uses the same hyperparameters as
Table~\ref{tab:baseline}'s SOLM row but is an independently run batch
of 3 runs, not the same runs reported twice; its Overall and
Abstention accuracy happen to round to the same values as
Table~\ref{tab:baseline}'s SOLM row, but the per-category breakdown
differs between the two batches, consistent with the run-to-run
variance discussed in Section~\ref{sec:models}. The $m=10$/$m=15$
rows are single runs. Ctx(tok) = average retrieved-context size in
tokens; Abst. = abstention accuracy; other column abbreviations as in
Table~\ref{tab:longmemeval}. We treat $m=10$ as the more representative
operating point given this tradeoff, rather than the single
highest-accuracy configuration ($m=15$).}
\label{tab:context-budget}
\end{table}

\subsection{Comparison to Flat Retrieval}
\label{sec:flat-retrieval}

Table~\ref{tab:baseline} compares SOLM against vanilla RAG
(Section~\ref{sec:setup}) at $m=5$ for both, with nearly identical
context sizes (1{,}381 vs.\ 1{,}168 tokens): our most controlled
comparison, since the gap is then attributable to retrieval itself,
not a larger generation context. As with Table~\ref{tab:ablation},
the Overall column's 3-run ranges never overlap (SOLM 75.5--76.4\%,
vanilla RAG 66.4--67.0\%; Section~\ref{sec:models} gives the source
of this variance), and the same McNemar's test
(Section~\ref{sec:ablation}) rejects the null here too
($\chi^2=15.86$, $p<0.0001$, $n=470$). The win is not uniform,
however: single-session-preference ties (52.2\% each), while SOLM
leads every other category.

\begin{table}[h]
\centering
\tiny
\resizebox{\linewidth}{!}{%
\begin{tabular}{lrrrrrrrrr}
\toprule
Method & Ctx(tok) & SS-User & SS-Asst & SS-Pref & Multi-S & Know-Upd & Temp-Reas & Overall & Abst. \\
\midrule
Vanilla RAG ($m=5$) & 1{,}168 & 89.6\% & 94.0\% & 52.2\% & 46.8\% & 78.7\% & 58.8\% & 66.7\% (66.4--67.0) & 85.6\% \\
SOLM ($k=20$, $m=5$) & 1{,}381 & 93.8\% & 95.8\% & 52.2\% & 62.0\% & 93.5\% & 67.2\% & \textbf{76.0\% (75.5--76.4)} & 83.3\% \\
\bottomrule
\end{tabular}%
}
\caption{SOLM versus flat similarity retrieval at nearly matched
context size, weak links on. Every column reports the mean across 3
independent runs; Overall additionally shows the range. Relative
improvement (mean): 13.8\%. Ctx(tok) =
average retrieved-context size in tokens; Abst. = abstention accuracy;
other column abbreviations as in Table~\ref{tab:longmemeval}.}
\label{tab:baseline}
\end{table}

\subsection{Comparison to Published Systems}

Table~\ref{tab:longmemeval} places SOLM's own LongMemEval-S
per-category results, generated using Gemini Flash 3.5 (without thinking / reasoning), alongside seven
other systems' published numbers on the same benchmark split
\citep{mirix,zep,mem0,memos,evermemos}. MIRIX, Zep, Mem0, Memobase,
MemU, and MemOS were all run on a GPT-4o-mini backbone
\citep{memos}. Despite far fewer LLM calls during memory
construction than these six systems (Section~\ref{sec:related}),
SOLM's overall accuracy (83.0\%) matches the strongest of these
seven systems (tied with EverMemOS); this is not a controlled
comparison (Limitations, Section~\ref{sec:discussion}), and
Table~\ref{tab:baseline}'s matched-backbone comparison isolates the
retrieval mechanism instead. Accuracy is uneven across categories:
single-session-preference is SOLM's weak point (46.7\%, lowest of
all eight rows), versus near-top results on single-session-assistant
(96.4\%) and knowledge-update (92.3\%).

\begin{table}[h]
\centering
\tiny
\resizebox{\linewidth}{!}{%
\begin{tabular}{lrrrrrrr}
\toprule
Method & SS-User & SS-Asst & SS-Pref & Multi-S & Know-Upd & Temp-Reas & Overall \\
\midrule
MIRIX \citep{mirix,memos} & 72.9\% & 63.6\% & 53.3\% & 30.1\% & 52.6\% & 25.6\% & 43.5\% \\
Zep \citep{zep,memos} & 92.9\% & 75.0\% & 53.3\% & 47.4\% & 74.4\% & 54.1\% & 63.8\% \\
Mem0 \citep{mem0,memos} & 82.9\% & 26.8\% & 90.0\% & 63.2\% & 66.7\% & 72.2\% & 66.4\% \\
Memobase \citep{memos} & 92.9\% & 23.2\% & 80.0\% & 66.9\% & 89.7\% & 75.9\% & 72.4\% \\
MemU \citep{memos} & 67.1\% & 19.6\% & 76.7\% & 42.1\% & 41.0\% & 17.3\% & 38.4\% \\
MemOS \citep{memos} & 95.7\% & 67.9\% & 96.7\% & 70.7\% & 74.3\% & 77.4\% & 77.8\% \\
EverMemOS \citep{evermemos} & 97.1\% & 85.7\% & 93.3\% & 73.7\% & 89.7\% & 77.4\% & 83.0\% \\
SOLM ($k=20$, $m=10$) & 91.4\% & 96.4\% & 46.7\% & 77.4\% & 92.3\% & 77.4\% & \textbf{83.0\%} \\
\bottomrule
\end{tabular}%
}
\caption{LongMemEval-S per-category accuracy. SOLM's results use
Gemini Flash 3.5 (without thinking / reasoning) for answer generation. SS-User/SS-Asst/SS-Pref =
single-session-user/assistant/preference; Multi-S = multi-session;
Know-Upd = knowledge-update; Temp-Reas = temporal-reasoning.}
\label{tab:longmemeval}
\end{table}

\subsection{Preliminary Results on LongMemEval-M}
\label{sec:longmemeval-m}

We use LongMemEval-M as an additional dataset, beyond
LongMemEval-S, for a preliminary scalability check. We evaluate
SOLM on the full 500-question LongMemEval-M set. None of the
seven systems in Table~\ref{tab:longmemeval} report results on
LongMemEval-M. This evaluation is therefore a standalone scalability
demonstration, not a competitive comparison. LongMemEval-M
haystacks average roughly 4{,}894 messages, an order of magnitude
larger than LongMemEval-S's $N \approx 500$; applying the depth-cap
heuristic from Section~\ref{sec:hyperparam-selection} ($n \approx
\lceil \log_b(N) \rceil$, $b=\mu=10$) to this larger $N$ gives $\lceil
\log_{10}(4894) \rceil = 4$ layers, i.e.\ a top-layer index of $n=3$
under our 0-indexed convention.

We exclude importance scoring (Section~\ref{sec:importance}) here for
a concrete infrastructural reason: scoring every message across
LongMemEval-M's full 500-haystack set ($\sim$4,894 messages/haystack)
would require $\sim$2.45 million calls to our local Qwen2.5-7B model,
intractable on our single consumer laptop. We instead fix every
message to a constant importance score; all other hyperparameters
match Table~\ref{tab:config}. This is a single run, not a mean over
multiple independent runs like Tables~\ref{tab:ablation}
and~\ref{tab:baseline}, so no range is reported.

Of these 500 questions, 30 are abstention variants; we exclude them
from the table below for consistency with Table~\ref{tab:ablation}'s
and Table~\ref{tab:baseline}'s convention of reporting regular and
abstention accuracy separately, leaving 470 regular questions
(knowledge-update 72, multi-session 121, single-session-assistant 56,
single-session-preference 30, single-session-user 64,
temporal-reasoning 127). Table~\ref{tab:longmemeval-m} reports the
result.

\begin{table}[h]
\centering
\tiny
\resizebox{\linewidth}{!}{%
\begin{tabular}{>{\raggedright\arraybackslash}p{3.1cm}rrrrrrr}
\toprule
Configuration & SS-User & SS-Asst & SS-Pref & Multi-S & Know-Upd & Temp-Reas & Overall \\
\midrule
SOLM, full 500-question set ($k=20$, $m=10$, $n=3$, no importance) & 85.9\% & 96.4\% & 30.0\% & 62.8\% & 90.3\% & 66.9\% & 73.2\% \\
\bottomrule
\end{tabular}%
}
\caption{SOLM accuracy on the full 500-question LongMemEval-M set
(470 regular questions, abstention excluded), no importance scoring,
$n=3$, single run. This configuration omits the layer-$n$
importance-based shortcut (Section~\ref{sec:importance}); results
characterize SOLM without this mechanism, not the full
architecture.}
\label{tab:longmemeval-m}
\end{table}

\section{Limitations}
\label{sec:discussion}

\begin{itemize}[leftmargin=*, itemindent=0pt]
    \item \textbf{Backbone-confounded published-system comparison.} Six
    of the seven systems in Table~\ref{tab:longmemeval} share a
    GPT-4o-mini backbone \citep{memos}, EverMemOS uses another, and
    SOLM uses Gemini Flash 3.5 (without thinking / reasoning),
    conflating architecture with generation model. Only
    Table~\ref{tab:baseline}'s matched-backbone comparison isolates
    the retrieval mechanism.

    \item \textbf{Single-session-preference weakness is a generation,
    not a retrieval, failure.} This is the one category where SOLM
    trails every other system in Table~\ref{tab:longmemeval}; at
    matched context size (Table~\ref{tab:baseline}), it ties vanilla
    RAG (52.2\% each). Session-level Recall@$k$ for this category, i.e.\
    considering only the top-$k$ of the $m=20$ memories retrieved per
    question, is 100\% at $k=5,10,20$, at or above the other
    single-session categories (Table~\ref{tab:recall-by-category},
    Appendix~\ref{sec:retrieval-recall}). That measurement used
    retrieval beam width 10, not the beam width 20 used for the
    accuracy numbers above; since a wider beam only enlarges the
    candidate pool considered at each layer (Section~\ref{sec:cost}),
    a recall already at this 100\% ceiling cannot be lower at beam
    width 20. So the correct content always reaches generation, yet
    accuracy is roughly half theirs.
    Unlike those categories' short, verbatim facts, preference
    answers require synthesizing an inferred judgment across
    scattered details, including what the user would \emph{not}
    want, which the ground truth always states explicitly. We
    attribute this to harder generation-side synthesis rather than
    retrieval; isolating which part fails (positive inference,
    negative inference, or rubric matching) is left to future work.
    We used the same generic answer-generation prompt across all six
    categories and did not attempt category-specific prompting or
    fine-tuning for this one.

    \item \textbf{LongMemEval-M results omit importance scoring.}
    The importance-driven layer-$n$ reference
    (Section~\ref{sec:importance}) was disabled for the
    LongMemEval-M run, driven by the compute cost of its linear call
    volume on the hardware available for that run
    (Section~\ref{sec:longmemeval-m}), not a controlled accuracy
    comparison. Table~\ref{tab:longmemeval-m}'s results therefore
    characterize SOLM without this mechanism, not the full
    architecture; we have not run a controlled on-vs-off ablation to
    measure what it would have added at this scale, and leave this
    to future work.

    \item \textbf{No formal test for cluster multimodality.} Cluster
    splitting is triggered purely by a quantization-error threshold
    ($qe_{\text{node}} > \tau \cdot qe_{\text{parent}}$), without a
    formal statistical test confirming a cluster's members are
    actually multimodal rather than just gradually more diffuse. A
    confirmatory multimodality test before committing to a split is
    a natural refinement left to future work.

    \item \textbf{No splitting ablation reported.} Unlike weak links
    (Table~\ref{tab:ablation}), we report no controlled on-vs-off
    splitting ablation: the dilution argument in
    Appendix~\ref{sec:dilution-proof} needs a cluster's member count
    $n$ to grow large, and LongMemEval-S's haystacks average only
    $N \approx 500$ messages (Section~\ref{sec:hyperparam-selection}),
    too few to accumulate the heterogeneity splitting addresses
    under our default hyperparameters.
\end{itemize}

\section{Conclusion}
\label{sec:conclusion}

We presented SOLM, a hierarchical memory architecture built entirely
through embedding-only computation (bottom-up cluster placement,
quantization-error-driven splitting, cross-branch weak links), with
one fixed call per query and one lightweight per-message
small-model call, far cheaper than prior systems' per-insertion
calls; we skipped this call only once, for the LongMemEval-M run
(Section~\ref{sec:longmemeval-m}), due to a compute constraint.
Weak links address
aggregation dilution, a structural risk we identified in
centroid-based hierarchical retrieval: a cluster's centroid can fail
to represent a member that would otherwise match a query well,
pruning it out of reach. A controlled ablation on LongMemEval-S (3
independent runs) showed weak links recover a substantial share of
this loss (7.7\% relative mean improvement, non-overlapping ranges),
and at matched context size SOLM outperformed flat similarity
retrieval by 13.8\% (relative mean improvement, likewise
non-overlapping across 3 runs). As a secondary, less controlled
comparison (six of seven other published systems share a
GPT-4o-mini backbone; SOLM uses Gemini Flash 3.5, without thinking
or reasoning), SOLM's accuracy was comparable to the strongest of
them despite far fewer LLM calls during construction, with
single-session-preference recall its main remaining weakness. These
results suggest competitive long-term memory accuracy does not
require scaling
LLM usage in proportion to memory volume.

\clearpage
\appendix
\section{Appendix}
\label{sec:appendix}

\subsection{Importance Scoring Prompt}

The following prompt is rendered once per ingested message and sent to
Qwen2.5-7B (Section~\ref{sec:importance}); only the \texttt{content}
placeholder is filled in.

\begin{Verbatim}[breaklines=true, breakanywhere=true, frame=single, fontsize=\footnotesize]
You are evaluating a memory an AI agent is about to store in its long-term memory system.

Rate how important this memory is on a scale of 0 to 9, where:
- 0-2: routine, forgettable content (small talk, one-off logistics, trivial remarks)
- 3-5: moderately useful context (project details, preferences, plans, casual facts worth
  some retention)
- 6-8: significant facts worth remembering long-term (deadlines, commitments,
  relationships, decisions)
- 9: critical information that must never be forgotten (medical conditions, safety-critical
  facts, explicit requests to remember something forever)

Memory content:
"""
{{ content }}
"""

Respond with ONLY a JSON object in this exact format, nothing else, no explanation:
{"importance": <integer from 0 to 9>}
\end{Verbatim}

\clearpage 

\subsection{Answer Generation Prompt}

The following prompt is rendered once per query and sent to Gemini
Flash 3.5, without thinking or reasoning (Section~\ref{sec:cost});
\texttt{query} and
\texttt{question\_date} come from the benchmark question, and
\texttt{memories} is the ranked list of retrieved layer-0 memories,
each with its own timestamp where available.

\begin{Verbatim}[breaklines=true, breakanywhere=true, frame=single, fontsize=\footnotesize]
You are answering a question using memories retrieved from a long-term memory system.
{% if question_date %}
The question is being asked on: {{ question_date }}
{% endif %}
Question:
{{ query }}

Retrieved Context, ordered from most to least relevant:
{% for memory in memories %}
{{ loop.index }}. {% if memory.date %}<date>[{{ memory.date }}]<date> {% endif %}
  <content>{{ memory.content }}</content>
{% endfor %}

Using only the information <content> in the context above, answer the question.
Each piece of <content> in context is timestamped with when it was said, where
available -- use these timestamps <date> to reason about ordering, duration,
and recency (e.g. which fact is more recent if two entries conflict).
If the context don't contain enough information to answer confidently,
say so clearly rather than guessing.

<important>
If you are asked about a specific amount / time. Always calculate with the
information you have provided with in the Context. Never answer that you cannot
calculate
</important>

Respond with ONLY a JSON object in this exact format, nothing else, no
explanation outside the JSON: {"answer": "<your answer as a string>"}
\end{Verbatim}

\clearpage 

\subsection{Configuration Used for Reported Results}

Table~\ref{tab:config} lists every lattice and retrieval hyperparameter
introduced in Section~\ref{sec:method}, alongside the value used to
produce every result in Section~\ref{sec:results}, except $k$ and $m$,
which vary by experiment and are already given in
Tables~\ref{tab:ablation}, \ref{tab:context-budget}, and
\ref{tab:baseline} themselves. As discussed in
Section~\ref{sec:setup}, these values were selected by manual
exploration against the evaluation set itself, not a held-out split;
we expect a practitioner deploying SOLM on a different workload to
retune them against their own data rather than reuse the values
reported here.

\begin{table}[h]
\centering
\small
\begin{tabular}{lll}
\toprule
Symbol & Description & Value \\
\midrule
$n$ & depth cap (\texttt{max\_layer}) & 2 \\
$\tau$ & split sensitivity: splits if $qe_{\text{node}} > \tau \cdot qe_{\text{parent}}$ & 0.9 \\
$\lambda$ & $qe$ accumulator decay rate & 0.5 \\
$\mu$ & minimum members before a split is checked & 10 \\
$\theta_{\text{join}}$ & join threshold (similarity for placement) & 0.85 \\
$\theta_{\text{imp}}$ & importance threshold for the layer-$n$ reference & 8 \\
$\tau_{\text{weak}}$ & weak-link creation threshold & 0.6 \\
$p_{\text{weak}}$ & weak-link cap per layer & 2 \\
$k_{\text{rrf}}$ & RRF damping constant (Section~\ref{sec:method}) & 15.0 \\
$h$ & weak-link traversal hop limit & 3 \\
$r$ & rerank-pool multiplier & 5 \\
$o$ & reranker chunk overlap (tokens) & 50 \\
\midrule
--- & importance-scoring model & Qwen2.5-7B \\
\bottomrule
\end{tabular}
\caption{Full configuration for every reported result, except $k$,
$m$, and $n$ (see Tables~\ref{tab:ablation}--\ref{tab:baseline} for
the values used in each LongMemEval-S experiment, and
Section~\ref{sec:longmemeval-m} for $n=3$ on LongMemEval-M).}
\label{tab:config}
\end{table}

\subsection{Retrieval Recall}
\label{sec:retrieval-recall}

As a retrieval-only diagnostic, separate from the accuracy-level
ablation in Table~\ref{tab:ablation}, we measure session-level
Recall@$k$: whether a retrieved memory's source session matches one
of a question's gold \texttt{answer\_session\_ids}, at $k \in
\{5,10,20\}$, with no generation or judging involved. Importance
scoring is on at its default threshold ($\theta_{\text{imp}}=8$,
Table~\ref{tab:config}) throughout this section. Each row
retrieves once at $m=20$ per question on LongMemEval-S; Recall@5/10
are read as prefixes of that same ranked list, so all three columns
come from one retrieval call, not three. We report this at beam
widths 5 and 10, weak links on and off; beam width 20 is left to
future work.

\begin{table}[h]
\centering
\small
\begin{tabular}{lrrr}
\toprule
Configuration & Recall@5 & Recall@10 & Recall@20 \\
\midrule
Beam width 5, weak links on & 91.3\% & 95.3\% & 96.6\% \\
Beam width 5, weak links off & 88.4\% & 92.1\% & 92.8\% \\
Beam width 10, weak links on & 92.4\% & 96.0\% & 98.0\% \\
Beam width 10, weak links off & 90.8\% & 94.2\% & 96.3\% \\
\bottomrule
\end{tabular}
\caption{Session-level Recall@$k$ on LongMemEval-S ($n=500$), $m=20$.
Beam width 5/weak-off is truncated at higher $k$: 161/500 questions
returned fewer than 10 candidates and 438/500 fewer than 20, so its
Recall@10/@20 reflect a much smaller retrieved set for most
questions and are not directly comparable to the other rows at
those columns. Beam width 5/weak-on is truncated similarly but far
less (35/500 below 20); beam width 10/weak-on is nearly unaffected
(2/500 below 20); beam width 10/weak-off falls in between (4/500
below 10, 168/500 below 20).}
\label{tab:retrieval-recall}
\end{table}

Two things stand out, with the second more informative than the
first. First, Recall@5, the only column unaffected by beam width
5/weak-off's truncation, is higher with weak links (91.3\% vs.\
88.4\%), corroborating Table~\ref{tab:ablation}'s accuracy-level
finding at the retrieval stage itself. Second, and more tellingly,
the truncation asymmetry: without weak links, the beam at width 5
fails to even surface 10 candidates for 161/500 questions, versus
just 4/500 with them. This suggests weak links' main contribution at
this beam width is enlarging the pool of candidates that reach the
reranker at all, not merely reordering an already-adequate one.
These readings are preliminary given the table is partial.

As a separate check, Table~\ref{tab:recall-by-category} breaks
session-level Recall@$k$ down by single-session category, on the
full 500-question set ($k=10$ beam width, weak links on).

\begin{table}[h]
\centering
\small
\begin{tabular}{lrrr}
\toprule
Category & Recall@5 & Recall@10 & Recall@20 \\
\midrule
Single-session-user & 98.6\% & 98.6\% & 98.6\% \\
Single-session-assistant & 100.0\% & 100.0\% & 100.0\% \\
Single-session-preference & 100.0\% & 100.0\% & 100.0\% \\
\bottomrule
\end{tabular}
\caption{Session-level Recall@$k$ by single-session category, full
500-question LongMemEval-S set, $k=10$ beam width, weak links on,
$m=20$. Single-session-preference's recall is not lower than the
other single-session categories (it is, if anything, marginally
higher), which is the basis for attributing that category's
accuracy gap (Section~\ref{sec:discussion}) to generation rather
than retrieval.}
\label{tab:recall-by-category}
\end{table}

\subsection{A Formal Argument for Aggregation Dilution}
\label{sec:dilution-proof}

Aggregation dilution (Section~\ref{sec:intro}) is stated informally
above as a structural risk. Here we derive it exactly.

\textbf{Setup.} Assume unit-normalized embeddings, so $\langle a,b
\rangle = \cos(a,b)$. A cluster has members $v_1,\dots,v_n$ with
centroid $c_n = \frac{1}{n}\sum_i v_i$, normalized to $\hat{c}_n =
c_n / \|c_n\|$. Let $q$ be a query, and suppose $v_1$ is a true
match with $\cos(q,v_1)=s$ close to 1, while the remaining $n-1$
members are background content.

\textbf{Fact 1 (raw similarity is an exact average).} By linearity,

$$\langle q, c_n\rangle = \Big\langle q,\ \frac{1}{n}\sum_i v_i\Big\rangle = \frac{1}{n}\sum_i \langle q,v_i\rangle = \frac{1}{n}\sum_i \cos(q,v_i).$$

\textbf{Fact 2 (centroid norm is governed by pairwise coherence).}

$$\|c_n\|^2 = \langle c_n,c_n\rangle = \frac{1}{n^2}\sum_{i,j}\langle v_i,v_j\rangle = \frac{1}{n^2}\Big[\underbrace{\textstyle\sum_i \langle v_i,v_i\rangle}_{=\,n} + \underbrace{\textstyle\sum_{i\ne j}\langle v_i,v_j\rangle}_{=\,n(n-1)\bar\rho_n}\Big] = \frac{1}{n} + \frac{n-1}{n}\bar\rho_n,$$

where $\bar\rho_n$ is the average pairwise similarity between
distinct members. As $n\to\infty$, if $\bar\rho_n\to\bar\rho$, then
$\|c_n\|\to\sqrt{\bar\rho}$.

\textbf{Theorem (dilution).} Assume the background members' average
similarity to $q$ converges, $\frac{1}{n-1}\sum_{i\ge2}\cos(q,v_i)
\to \bar{b}$ as $n\to\infty$, with $\bar{b}\ne s$. Splitting the sum
in Fact 1,

$$\frac{1}{n}\sum_i\cos(q,v_i) = \frac{1}{n}s + \frac{n-1}{n}\cdot\frac{1}{n-1}\sum_{i\ge2}\cos(q,v_i) \;\longrightarrow\; 0\cdot s + 1\cdot\bar{b} = \bar{b}.$$

The true match's own term is scaled by $1/n\to0$: its similarity $s$
never changes, but its \emph{share} of the average vanishes.
Combined with Fact 2,

$$\cos(q,\hat{c}_n) = \frac{\langle q,c_n\rangle}{\|c_n\|} \;\longrightarrow\; \frac{\bar{b}}{\sqrt{\bar\rho}},$$

independent of $s$.

\textbf{Corollary (pruning failure).} If retrieval prunes whenever
$\cos(q,\hat{c}) < \tau_{\text{prune}}$, and $\bar{b}/\sqrt{\bar\rho}
< \tau_{\text{prune}} \le s$, then since $\cos(q,\hat{c}_n) \to
\bar{b}/\sqrt{\bar\rho}$, there is a finite $n^*$ such that for all
$n > n^*$, the cluster is pruned despite containing a perfect match.

SOLM's centroid update (Section~\ref{sec:method}) is count-weighted:
$c \leftarrow \frac{n_c \cdot c + v_{\text{new}}}{n_c+1}$. This is
exactly the weighted-mean-of-sub-means identity, so a node at any
layer is \emph{exactly} the flat average over all its leaf
descendants, not merely an approximation of it; the theorem above
applies directly to any node, with $n$ equal to that node's total
leaf count. Splitting (Section~\ref{sec:splitting}) bounds $n$ per
node by capping how large a cluster grows before dividing, which
directly limits the dilution derived above.


\clearpage
\begin{thebibliography}{9}

\bibitem{mirix}
Yu Wang and Xi Chen.
MIRIX: Multi-Agent Memory System for LLM-Based Agents.
arXiv:2507.07957, 2025.

\bibitem{mem0}
Prateek Chhikara, Dev Khant, Saket Aryan, Taranjeet Singh, and Deshraj Yadav.
Mem0: Building Production-Ready AI Agents with Scalable Long-Term Memory.
arXiv:2504.19413, 2025.

\bibitem{evermemos}
Chuanrui Hu, Xingze Gao, Zuyi Zhou, Dannong Xu, Yi Bai, Xintong Li, Hui Zhang, Tong Li, Chong Zhang, Lidong Bing, and Yafeng Deng.
EverMemOS: A Self-Organizing Memory Operating System for Structured Long-Horizon Reasoning.
arXiv:2601.02163, 2026.

\bibitem{longmemeval}
Di Wu, Hongwei Wang, Wenhao Yu, Yuwei Zhang, Kai-Wei Chang, and Dong Yu.
LongMemEval: Benchmarking Chat Assistants on Long-Term Interactive Memory.
\textit{ICLR}, 2025.
arXiv:2410.10813.

\bibitem{amem}
Wujiang Xu, Zujie Liang, Kai Mei, Hang Gao, Juntao Tan, and Yongfeng Zhang.
A-MEM: Agentic Memory for LLM Agents.
arXiv:2502.12110, 2025.

\bibitem{memtree}
Alireza Rezazadeh, Zichao Li, Wei Wei, and Yujia Bao.
From Isolated Conversations to Hierarchical Schemas: Dynamic Tree Memory Representation for LLMs.
arXiv:2410.14052, 2024.

\bibitem{zep}
Preston Rasmussen, Pavlo Paliychuk, Travis Beauvais, Jack Ryan, and Daniel Chalef.
Zep: A Temporal Knowledge Graph Architecture for Agent Memory.
arXiv:2501.13956, 2025.

\bibitem{memos}
Zhiyu Li, Chenyang Xi, Chunyu Li, et al.
MemOS: A Memory OS for AI System.
arXiv:2507.03724, 2025.

\bibitem{cormack2009reciprocal}
Gordon V. Cormack, Charles L. A. Clarke, and Stefan Buettcher.
Reciprocal Rank Fusion Outperforms Condorcet and Individual Rank Learning Methods.
\textit{Proceedings of the 32nd International ACM SIGIR Conference on Research and Development in Information Retrieval (SIGIR)}, 2009.

\bibitem{nogueira2019passage}
Rodrigo Nogueira and Kyunghyun Cho.
Passage Re-ranking with BERT.
arXiv:1901.04085, 2019.

\end{thebibliography}
\end{document}